\documentclass{article}

\PassOptionsToPackage{numbers, compress}{natbib}

\usepackage[dblblindworkshop, final]{neurips_2026}
\workshoptitle{VLM4RWD}

\usepackage[utf8]{inputenc} 
\usepackage[T1]{fontenc}    
\usepackage{hyperref}       
\usepackage{url}            
\usepackage{booktabs}       
\usepackage{amsfonts}       
\usepackage{nicefrac}       
\usepackage{microtype}      

\usepackage{graphicx}
\usepackage{wrapfig}
\usepackage{subcaption}
\usepackage{caption}

\usepackage{algorithm}
\usepackage{algpseudocode}
\usepackage{amsmath}

\usepackage{multirow}
\usepackage[table]{xcolor}
\usepackage{longtable}

\hypersetup{hidelinks}

\title{NegSep: Analyzing and Mitigating Background Shortcuts in Negative-Label Zero-Shot OOD Detection}

\author{%
  Kahyeon Kim \\
  Department of Artificial Intelligence \\
  Chung-Ang University \\
  Seoul, Republic of Korea \\
  \texttt{kahyun0817@cau.ac.kr} \\
  \And
  Eunju Lee  \\
  Department of Imaging Science and Arts \\ 
  Chung-Ang University \\
  Seoul, Republic of Korea \\
  \texttt{dmswn5829@cau.ac.kr} \\
  \And
  Keunhyeung Park\thanks{Currently at: FnGuide, keunhyeung@fnguide.com} \\
  Department of Artificial Intelligence \\
  Chung-Ang University \\
  Seoul, Republic of Korea \\
  \texttt{synoark99@cau.ac.kr} \\
  \And
  Junehyoung Kwon \\
  Department of Artificial Intelligence\\
  Chung-Ang University \\
  Seoul, Republic of Korea \\
  \texttt{dirchdmltnv@cau.ac.kr} \\
  \And
  Yoonji Lee\thanks{Currently at: Ontact Health Inc., yj.lee@ontacthealth.com} \\
  Department of Artificial Intelligence \\
  Chung-Ang University \\
  Seoul, Republic of Korea \\
  \texttt{pioneer0305@cau.ac.kr} \\
  \And
  Hayeong Ryu \\
  Department of Artificial Intelligence\\
  Chung-Ang University \\
  Seoul, Republic of Korea \\
  \texttt{bluebarry37@cau.ac.kr} \\
  \And
  YoungBin Kim \\
  Department of Imaging Science and Arts and\\ Artificial Intelligence \\
  Chung-Ang University \\
  Seoul, Republic of Korea \\
  \texttt{ybkim85@cau.ac.kr} \\
}

\begin{document}

\maketitle

\begin{abstract}
Vision-language models (VLMs), such as CLIP, have shown strong capabilities in zero-shot out-of-distribution (OOD) detection.
However, negative-label-based approaches remain vulnerable to background shortcuts, where contextual cues spuriously attract OOD images toward in-distribution (ID) labels.
We analyze this failure by examining the semantic composition of the negative label space and how heterogeneous negative evidence is jointly scored. Based on this analysis, we propose NegSep, a training-free framework that separates negative labels into background-related and non-background subsets and evaluates them through independently normalized scoring branches. Shortcut-prone subset and branch-level analyses show that background-related negative evidence provides complementary OOD signals for shortcut-induced false ID acceptances.
Experiments across multiple OOD benchmarks demonstrate that NegSep substantially improves robustness under background shortcuts while remaining competitive on standard OOD benchmarks, without retraining, prompt tuning, or region-level supervision.
\end{abstract}

\section{Introduction}

Deep learning models deployed in real-world environments frequently encounter samples from classes outside the training distribution, referred to as Out-of-Distribution (OOD) data~\cite{fort2021exploringlimitsoutofdistributiondetectio}. When a model produces high-confidence yet erroneous predictions for these OOD samples, it can create significant security vulnerabilities and safety risks in critical fields such as autonomous driving and medical diagnosis~\cite{nguyen2015deepneuralnetworkseasily}. To address this, OOD detection, which aims to identify and reject non-target samples, has become an important research topic and a new evaluation standard in the field~\cite{NEURIPS2020_f5496252}.
Training-free OOD detection is particularly attractive in open-world settings, as it avoids labeled OOD data collection and retraining for unseen categories.
With the success of CLIP~\cite{radford2021learningtransferablevisualmodels}, pre-trained Vision-Language Models (VLMs) have become increasingly prominent for this purpose~\cite{ming2022delving,jiang2024negativelabelguidedood}.

Among training-free VLM-based approaches, negative-label-based methods distinguish OOD samples by contrasting ID labels with external negative concepts~\cite{jiang2024negativelabelguidedood,chen2024conjugatedsemanticpoolimproves,Ansari_2025_ICCV}.
NegLabel~\cite{jiang2024negativelabelguidedood} utilizes relative similarity scores against negative labels extracted from external lexicons to distinguish OOD samples~\cite{fellbaum1998wordnet}. Subsequent works such as CSP~\cite{chen2024conjugatedsemanticpoolimproves} and NegRefine~\cite{Ansari_2025_ICCV} have further improved precision by introducing superordinate concepts and LLM-driven label refinement, respectively. By leveraging external knowledge, these methods have achieved strong zero-shot performance across diverse domains without requiring additional training.
However, how background shortcuts interact with the negative-label space and its scoring mechanism remains underexplored.

\begin{figure*}[t]
    \centering
    \begin{subfigure}{0.48\textwidth}
        \centering
        \includegraphics[width=\linewidth,height=4cm,keepaspectratio]{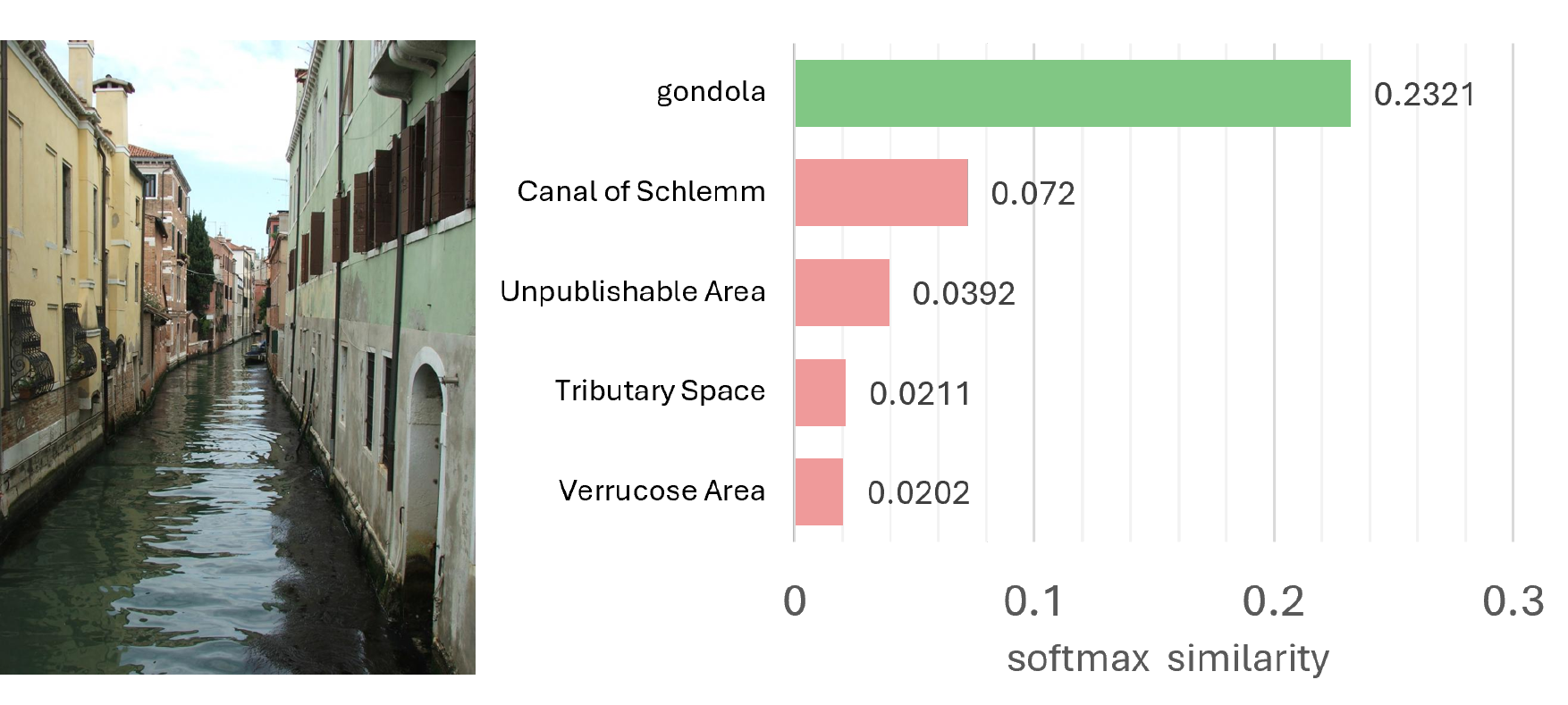}
        \caption{Shortcut-Induced False ID Match.}
        \label{fig:intro_a}
    \end{subfigure}
    \hfill
    \begin{subfigure}{0.48\textwidth}
        \centering
        \includegraphics[width=\linewidth,height=3.5cm,keepaspectratio]{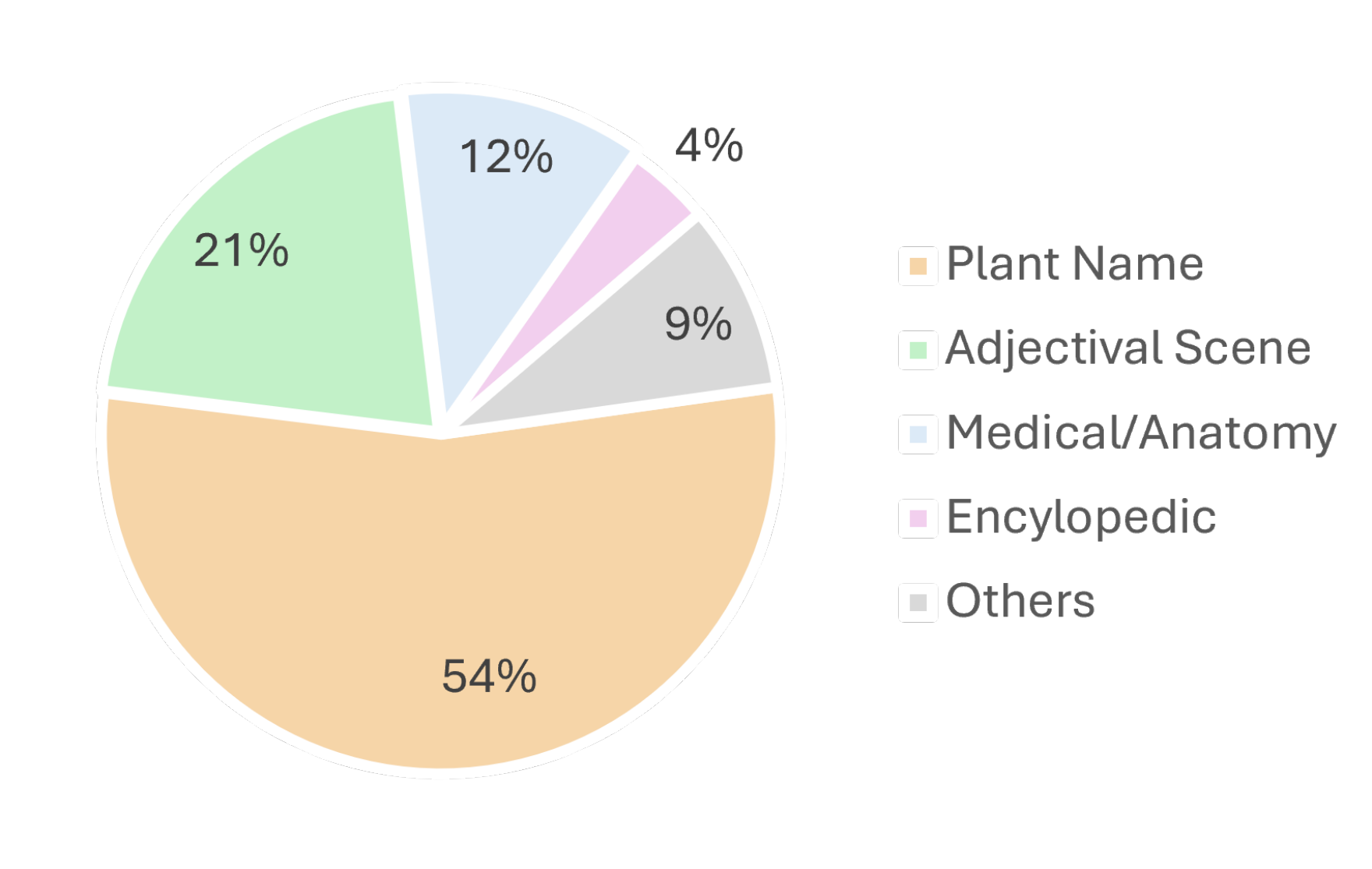}
        \caption{Composition of the Negative Label Lexicon.}
        \label{fig:intro_b}
    \end{subfigure}
    \caption{Background-shortcut failure in negative-label OOD detection. Background cues can spuriously attract an OOD image toward an ID label, while the negative label lexicon exhibits imbalanced semantic coverage with relatively few scene-related concepts.}
    \label{fig:intro}
\end{figure*}

Despite these advancements, negative-label-based OOD detection remains vulnerable to CLIP's background shortcut behavior.
In particular, contextual cues can spuriously increase similarity to ID labels even when the corresponding object is absent, leading to shortcut-induced false ID acceptance. As shown in Fig.~\ref{fig:intro_a}, a canal scene is falsely matched to the ID label \textit{Gondola}, driven by contextual cues such as waterways and surrounding architecture. This illustrates a background-shortcut failure in similarity-based OOD scoring, where contextual cues create spurious attraction toward an ID label.
Such failures are particularly relevant when OOD images contain strong scene or environmental cues.

Our analysis reveals a compositional imbalance in the negative label pool, as illustrated in Fig.~\ref{fig:intro_b}, with many fine-grained taxonomic terms but relatively few concepts capturing scene-level context.
This imbalance can limit the negative evidence available against shortcut-inducing environmental cues.
At the same time, existing methods typically evaluate heterogeneous negative concepts within a shared scoring structure, without explicitly distinguishing background-related from non-background semantic evidence.
These observations suggest that preserving the two types of negative evidence separately may improve robustness to background shortcuts.

Based on these observations, we propose NegSep, a training-free mitigation that explicitly separates background-related and non-background evidence within the negative label space.
NegSep first partitions negative labels according to their semantic relation to background context and then evaluates the two subsets through independently normalized scoring branches.
This design preserves the contribution of each semantic group before aggregation, allowing background-related negative evidence to complement general semantic evidence when shortcut cues spuriously attract an OOD image toward ID labels.

Our contributions are summarized as follows:
\begin{itemize}
    \item We analyze background-shortcut failures in negative-label-based zero-shot OOD detection, highlighting imbalanced negative-label composition and the shared treatment of
    heterogeneous negative evidence.

    \item Based on this analysis, we introduce NegSep, a training-free mitigation that separates background-related and non-background negative labels and evaluates their evidence through independently normalized scoring branches.

    \item Through shortcut-prone subset, branch-level, and random-partition analyses, we show that background-related negative evidence provides complementary OOD signals for shortcut-induced false ID acceptances, while NegSep remains competitive on standard and object-centric OOD benchmarks with minimal computational overhead.
\end{itemize}

\section{Related Work}

\subsection{VLM-based OOD Detection}
Few-shot OOD detection methods adapt pre-trained VLMs using limited ID supervision. LoCoOp~\cite{miyai2023locoopfewshotoutofdistributiondetection} treats irrelevant local regions as OOD signals, while SCT~\cite{yu2024selfcalibrated} refines the training objective. Other approaches construct negative or OOD prompts, synthesize outliers, or explicitly reduce background shortcuts through additional supervision~\cite{bai2024idlikepromptlearningfewshot,zhang2024laptlabeldrivenautomatedprompt,sun2024clipdrivenoutlierssynthesisfewshot,11094344}. Despite their effectiveness, these methods require few-shot training, prompt optimization, synthesized data, or auxiliary supervision.

Training-free approaches instead detect OOD samples directly from pre-trained VLM representations~\cite{radford2021learningtransferablevisualmodels,ming2022delving,demirel2025outofdistributiondetectionrelativeangles}. ZOC~\cite{Esmaeilpour_2022} generates candidate OOD descriptions, MCM~\cite{ming2022delving} uses confidence over ID labels, CLIPN~\cite{wang2023clipnzeroshotooddetection} models non-membership through a ``No'' text branch, and DPM~\cite{10.1007/978-3-031-73013-9_16} exploits global and local patterns. While these methods avoid additional training, similarity-based scoring can remain sensitive to contextual or background cues.

\noindent\textbf{Negative Label-based Methods}
Negative-label-based methods improve training-free OOD detection by contrasting ID classes with external negative concepts. NegLabel~\cite{jiang2024negativelabelguidedood} introduces a large WordNet-derived negative vocabulary~\cite{fellbaum1998wordnet}, while CSP~\cite{chen2024conjugatedsemanticpoolimproves} expands semantic coverage through additional concepts. Subsequent approaches introduce contrastive constraints, adaptive negative prompts or proxies, and LLM-based vocabulary refinement~\cite{le2026dualcnst,zhang2024adanegadaptivenegativeproxy,li2024learningtransferablenegativeprompts,Ansari_2025_ICCV}. In particular, NegRefine~\cite{Ansari_2025_ICCV} improves negative-label quality through LLM-guided refinement. However, these methods largely treat the resulting negative labels within a common scoring structure, without explicitly distinguishing background-related from non-background semantic evidence. Moreover, their negative label spaces can remain compositionally imbalanced, with dense taxonomic concepts but limited scene-level coverage.

\subsection{Background Shortcuts in VLMs}
Background shortcuts and spurious correlations are known to cause models to rely on contextual cues rather than intrinsic object semantics~\cite{Geirhos_2020,sagawa2019distributionally,li2023whacamoledilemmashortcutscome}, which can lead to high-confidence false acceptance in OOD detection~\cite{ming2021impactspuriouscorrelationoutofdistribution}. Recent studies show that VLMs also inherit such biases despite large-scale pre-training, often associating objects with their co-occurring environments~\cite{ming2022delving}. Existing approaches such as LoCoOp, OSPCoOp, and SCT mitigate these effects through prompt learning or additional supervision, while related work also explores representation calibration for group robustness~\cite{miyai2023locoopfewshotoutofdistributiondetection,11094344,yu2024selfcalibrated,you2024calibrating}. ArGue~\cite{tian2024argue} improves robustness to spurious correlations using LLM-generated negative visual attributes during prompt tuning. Unlike ArGue~\cite{tian2024argue} and OSPCoOp~\cite{11094344}, which require prompt tuning or region-level supervision, NegSep mitigates background shortcuts entirely training-free by separating background-related concepts within the negative-label space.

\section{Method}
\label{sec:method}

\subsection{Preliminaries}
\noindent\textbf{Problem Definition.}
Given a set of ID class labels $Y_{in} = \{y_1, y_2, \dots, y_K\}$, where $y_i$ represents the textual label for class $i$, the task of zero-shot OOD detection is to determine whether an input image $x$ belongs to one of the $K$ classes in $Y_{in}$ or to an OOD set $Y_{ood}$. The OOD set consists of unknown classes $Y_{ood} = \{y_{K+1}, \dots, y_{K+O}\}$ that fall outside the ID label space. To perform this classification, we define an ID scoring function $S(x)$ that assigns higher scores to ID samples and lower scores to OOD samples. For a given threshold $\gamma$, an image $x$ is classified as ID if $S(x) \ge \gamma$, and as OOD otherwise.

\noindent\textbf{VLM-based Classification and Scoring.} 
Vision-Language Models, specifically CLIP~\cite{radford2021learningtransferablevisualmodels}, consist of an image encoder $f_{img}$ and a text encoder $f_{txt}$ that map inputs into a shared $D$-dimensional feature space. For a downstream classification task, a global image feature $F^V$ is extracted from image $x$, and text features $f_{txt}(t_k)$ are obtained for each label $y_k$ using a prompt $t_k$. Recent negative label-based methods leverage an additional set of negative labels $Y_{neg} = \{\bar{y}_1, \dots, \bar{y}_M\}$ to better distinguish OOD samples. The standard ID score for these methods is typically calculated as:
\begin{equation}
    S_{NegLabel}(x) = 
    \frac{\sum_{i=1}^{K} e^{sim(x, y_i) / \tau}}
    {\sum_{i=1}^{K} e^{sim(x, y_i) / \tau} + \sum_{j=1}^{M} e^{sim(x, \bar{y}_j) / \tau}}
    \label{eq:neglabel}
\end{equation}
where $sim(\cdot)$ denotes the cosine similarity and $\tau$ is the temperature parameter. This function measures the overall attraction of the image toward the ID classes relative to the negative label pool.

\begin{figure*}[t]
  \centering
  \includegraphics[width=\textwidth,height=5.6cm,keepaspectratio]{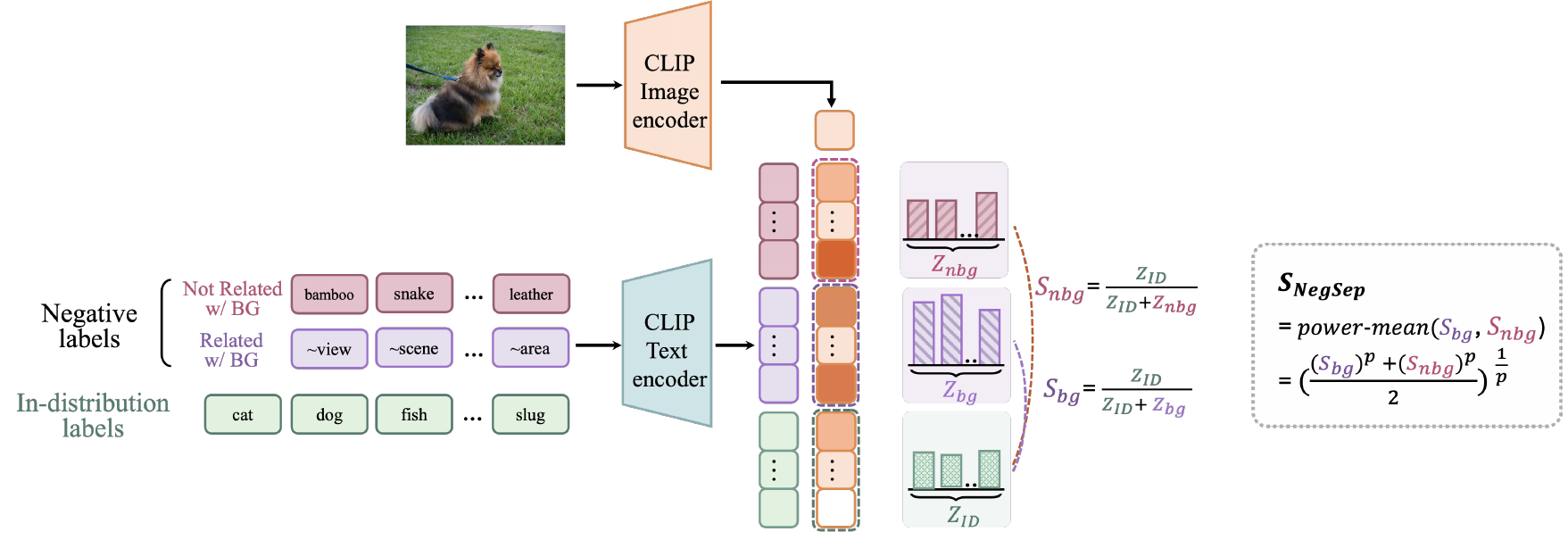}
  \caption{Overview of NegSep. NegSep decomposes negative labels into background-related and non-background subsets and computes decoupled scores with separate normalization terms, $Z_{bg}$ and $Z_{nbg}$. This design preserves evidence from the two semantic groups separately before aggregation, providing complementary OOD evidence under shortcut-induced ID-label attraction.}
  \label{fig:negsep_overview}
\end{figure*}

\subsection{NegSep}
\noindent\textbf{Background-Aware Negative Label Decomposition.}
Commonly used negative label pools exhibit imbalanced semantic coverage, containing many fine-grained taxonomic terms but few labels describing scene-level context. As illustrated in Fig.~\ref{fig:negsep_overview}, NegSep partitions the negative label set into background-related labels ($\bar{y}^{bg}$) and non-background-related labels ($\bar{y}^{nbg}$), enabling background-related negative evidence to be modeled separately from the remaining semantic contrast. This separation accounts for the fact that CLIP similarity may arise from either object semantics or correlated scene context. The detailed procedure is summarized in Algorithm~\ref{alg:negsep}. The noun partition is also stable across different instruction-tuned LLMs; detailed comparisons are provided in Appendix~\ref{sec:llm_comparison}.

\noindent\textit{(1) Headword-based classification for adjectives.}
For adjective labels, we identify headwords denoting spatial, scenic, or environmental contexts, such as `space', `vista', `area', `landscape', `scene', and `place'. Terms ending with these headwords are assigned to the background label set ($Y_{neg}^{bg}$), isolating descriptions that primarily characterize the surrounding scene rather than intrinsic object properties.

\noindent\textit{(2) Multi-pass semantic classification for nouns.}
For noun labels, we use an LLM-based three-pass classification to identify scene-centric concepts that may induce background shortcuts in CLIP. A noun is assigned to $\bar{y}^{bg}$ if it is identified as (A) a toponym or named geographic place, (B) man-made infrastructure, or (C) a landform or geological formation. This process captures environmental and infrastructural concepts that remain underrepresented in the refined negative label space.

\begin{algorithm}[t]
\caption{Background-aware Negative Label Decomposition}
\label{alg:negsep}
\small
\begin{algorithmic}[1]
\Require $Y^{noun}_{neg}$, $Y^{adj}_{neg}$, LLM
\Ensure $Y^{bg}_{neg}$, $Y^{nbg}_{neg}$

\State $Y^{bg}_{neg}, Y^{nbg}_{neg} \gets \emptyset, \emptyset$
\State $S_{bg} \gets \{\texttt{pattern, space, vista, view, area, landscape, scene, environment, place}\}$

\For{$a \in Y^{adj}_{neg}$}
    \State Add $a$ to $Y^{bg}_{neg}$ if $suffix(a) \in S_{bg}$; otherwise to $Y^{nbg}_{neg}$
\EndFor

\For{$w \in Y^{noun}_{neg}$}
    \State $R_k \gets \mathrm{LLM}(k,w), \quad k \in \{A,B,C\}$
    \State Add $w$ to $Y^{bg}_{neg}$ if $\exists k : R_k=\texttt{Yes}$; otherwise to $Y^{nbg}_{neg}$
\EndFor

\State \Return $Y^{bg}_{neg}, Y^{nbg}_{neg}$
\end{algorithmic}

\vspace{2pt}
\noindent\footnotesize\textbf{LLM prompts.}
(A) toponym/geographic place,
(B) man-made place/infrastructure, and
(C) landform/geological formation.
\end{algorithm}
\noindent\textbf{Decoupled Scoring Function.}
The two resulting subsets are processed through independent scoring branches with separate normalization terms, as shown in Fig.~\ref{fig:negsep_overview}.
In conventional formulations that contrast ID labels with a single negative pool, heterogeneous negative concepts are coupled within the same denominator.
This shared normalization does not preserve the contribution of background-related and non-background evidence separately, which can obscure complementary signals under shortcut-inducing background cues.
To mitigate this effect, we propose $S_{NegSep}$, which contrasts ID labels separately against background-related and non-background negative labels.
This decoupled normalization preserves the relative evidence within each semantic group, enabling background-related and non-background semantic evidence to be evaluated independently before aggregation.

Following the grouping scheme of NegLabel~\cite{jiang2024negativelabelguidedood}, we partition each negative label set into $G$ approximately uniform groups and average the corresponding partial scores. Specifically, let $\{\mathcal{G}^{bg}_{g}\}_{g=1}^{G}$ denote an approximately uniform partition of the $M_{bg}$ background-related negative labels, where $|\mathcal{G}^{bg}_{g}| \approx M_{bg}/G$. The $g$-th background-group score and the corresponding branch score obtained by averaging across groups are defined as:

\begin{equation}
s^{bg}_{g}(x)=
\frac{\sum_{i=1}^{K} e^{sim(x,y_i)/\tau}}
{\sum_{i=1}^{K} e^{sim(x,y_i)/\tau}
+\sum_{j\in\mathcal{G}^{bg}_{g}} e^{sim(x,\bar{y}^{bg}_{j})/\tau}},
\qquad
S_{bg}(x)=\frac{1}{G}\sum_{g=1}^{G}s^{bg}_{g}(x).
\label{eq:s_bg}
\end{equation}

Here, $\bar{y}^{bg}_{j}$ denotes a background-related negative label. This branch measures the attraction of an image $x$ toward ID classes relative to common background or environmental concepts.

Similarly, let $\{\mathcal{G}^{nbg}_{g}\}_{g=1}^{G}$ denote an approximately uniform partition of the $M_{nbg}$ non-background negative labels, where $|\mathcal{G}^{nbg}_{g}| \approx M_{nbg}/G$. The $g$-th non-background-group score and the corresponding branch score obtained by averaging across groups are defined as:

\begin{equation}
s^{nbg}_{g}(x)=
\frac{\sum_{i=1}^{K} e^{sim(x,y_i)/\tau}}
{\sum_{i=1}^{K} e^{sim(x,y_i)/\tau}
+\sum_{j\in\mathcal{G}^{nbg}_{g}} e^{sim(x,\bar{y}^{nbg}_{j})/\tau}},
\qquad
S_{nbg}(x)=\frac{1}{G}\sum_{g=1}^{G}s^{nbg}_{g}(x).
\label{eq:s_nbg}
\end{equation}

Here, $\bar{y}^{nbg}_{j}$ denotes a non-background negative label, and $S_{nbg}$ measures ID attraction relative to the remaining non-background semantic concepts.

Finally, we aggregate the two branch scores using a generalized power mean:
\begin{equation}
    S_{NegSep}(x) =
    \left( \frac{S_{bg}(x)^p + S_{nbg}(x)^p}{2} \right)^{1/p}.
    \label{eq:s_negsep}
\end{equation}
We set
$p = 2$, corresponding to the quadratic mean, which moderately emphasizes the branch with stronger ID evidence while retaining both branches, unlike hard selection with the maximum operator.

\section{Experiments}
\label{sec:experiments}

\subsection{Experimental Setup}
\noindent\textbf{Datasets and Benchmarks.} To evaluate the zero-shot OOD detection performance of our proposed method, we utilize ImageNet-1K~\cite{deng2009imagenet} as the ID dataset, following the standard protocol. For OOD benchmarks, we employ four widely recognized datasets: iNaturalist~\cite{van2018inaturalist}, SUN~\cite{xiao2010sun}, Places~\cite{zhou2017places}, and Textures~\cite{cimpoi2014describing}. We use the WaterBirds--Placesbg task from the Spurious OOD benchmark~\cite{ming2021impactspuriouscorrelationoutofdistribution} to specifically measure robustness against spurious background correlations. We also conduct experiments on subsets of ImageNet-1K, namely ImageNet-10, ImageNet-20, and ImageNet-99, to test detection efficacy under varying class densities.

\noindent\textbf{Evaluation Metrics.} Following prior work, we report the False Positive Rate at 95\% True Positive Rate (FPR95)
and the Area Under the Receiver Operating Characteristic curve (AUROC), where lower FPR95
and higher AUROC indicate better performance.

\noindent\textbf{Baselines.}
We compare NegSep with representative CLIP-based OOD detection methods, covering both training-free and few-shot prompt-learning approaches. Training-free baselines include score-based methods such as ZOC~\cite{Esmaeilpour_2022}, MCM~\cite{ming2022delving}, CLIPN~\cite{wang2023clipnzeroshotooddetection}, and DualCnst~\cite{le2026dualcnst}, as well as negative-label-based methods such as NegLabel~\cite{jiang2024negativelabelguidedood}, CSP~\cite{chen2024conjugatedsemanticpoolimproves}, and NegRefine~\cite{Ansari_2025_ICCV}. We also report few-shot prompt-learning methods, including CoOp~\cite{Zhou_2022}, LoCoOp~\cite{miyai2023locoopfewshotoutofdistributiondetection}, SCT~\cite{yu2024selfcalibrated}, and OSPCoOp~\cite{11094344}, for reference. For fair training-free comparison, we follow the official implementations and matched evaluation settings when applicable, with additional details provided in Appendix~\ref{sec:baselines}.

\noindent\textbf{Implementation Details.}
Our framework uses CLIP with the ViT-B/16 backbone as the primary vision-language encoder, following NegRefine~\cite{Ansari_2025_ICCV} for the base CLIP text prompt templates.
Background-aware label classification is performed once offline using Qwen2.5-14B-Instruct~\cite{qwen2025qwen25technicalreport}.
Thus, the LLM affects only the construction of the negative label partition, while the OOD score is computed using pre-computed text embeddings and CLIP similarities.
We set the temperature parameter to $\tau=0.01$, use $G=10$ negative-label groups following NegLabel~\cite{jiang2024negativelabelguidedood}, and adopt the generalized power mean with $p=2$ to fuse the decoupled scores.
All experiments are conducted in a zero-shot setting without fine-tuning or training on the ID or OOD datasets.


\begin{table*}[t]
\centering
\caption{Standard OOD detection results on ImageNet-1K. Training-free methods use the CLIP ViT-B/16 backbone. Bold and underline indicate the best and second-best results within the negative-label methods, respectively.}
\label{tab:main_benchmark}
\resizebox{\textwidth}{!}{
\begin{tabular}{l cc|cc|cc|cc|cc}
\toprule
\multirow{2}{*}{Methods}
& \multicolumn{2}{c|}{iNaturalist}
& \multicolumn{2}{c|}{SUN}
& \multicolumn{2}{c|}{Places}
& \multicolumn{2}{c|}{Textures}
& \multicolumn{2}{c}{Average} \\

\cmidrule(lr){2-3}\cmidrule(lr){4-5}\cmidrule(lr){6-7}\cmidrule(lr){8-9}\cmidrule(lr){10-11}

& AUROC $\uparrow$ & FPR95 $\downarrow$
& AUROC $\uparrow$ & FPR95 $\downarrow$
& AUROC $\uparrow$ & FPR95 $\downarrow$
& AUROC $\uparrow$ & FPR95 $\downarrow$
& AUROC $\uparrow$ & FPR95 $\downarrow$ \\
\midrule
\multicolumn{11}{c}{Requires few-shot training (or w/ fine-tuning)} \\
\midrule
CoOp~\cite{Zhou_2022}      & 96.62 & 14.60 & 92.65 & 28.49 & 89.98 & 36.49 & 88.03 & 43.13 & 91.82 & 30.68 \\
LoCoOp~\cite{miyai2023locoopfewshotoutofdistributiondetection}    & 96.86 & 16.05 & 95.07 & 23.44 & 91.98 & 32.87 & 90.19 & 42.28 & 93.53 & 28.66 \\
SCT~\cite{yu2024selfcalibrated}       & 95.86 & 13.94 & 95.33 & 20.55 & 92.24 & 29.86 & 89.06 & 41.51 & 93.12 & 26.47 \\
OSPCoOp~\cite{11094344}   & 97.13 & 15.25 & 96.74 & 18.26 & 94.01 & 25.74 & 91.13 & 41.26 & 94.75 & 25.13 \\
\midrule
\multicolumn{11}{c}{Training-free methods} \\
\midrule
ZOC~\cite{Esmaeilpour_2022}       & 86.09 & 87.30 & 81.20 & 81.51 & 83.39 & 73.06 & 76.46 & 98.80 & 81.79 & 85.17 \\
MCM~\cite{ming2022delving}       & 94.59 & 32.20 & 92.25 & 38.80 & 90.31 & 46.20 & 86.12 & 58.50 & 90.82 & 43.93 \\
CLIPN~\cite{wang2023clipnzeroshotooddetection}     & 96.20 & 19.11 & 93.93 & 26.17 & 92.28 & 33.45 & 90.93 & 40.83 & 93.34 & 29.89 \\
DualCnst~\cite{le2026dualcnst}  & 99.70 & 0.98  & 95.66 & 18.13 & 91.81 & 31.77 & 91.73 & 34.91 & 94.73 & 21.45 \\
\midrule
\multicolumn{11}{c}{Negative label-based methods} \\
\midrule
NegLabel~\cite{jiang2024negativelabelguidedood}
& 99.49 & 1.91
& \underline{95.49} & \underline{20.53}
& \underline{91.64} & \underline{35.59}
& 90.22 & 38.54
& 94.21 & 24.14 \\

CSP~\cite{chen2024conjugatedsemanticpoolimproves}
& \underline{99.60} & 1.54
& \textbf{96.66} & \textbf{13.66}
& \textbf{92.90} & \textbf{29.32}
& 93.86 & 43.56
& \textbf{95.76} & 22.02 \\

NegRefine~\cite{Ansari_2025_ICCV}
& 99.57 & \underline{1.47}
& 94.64 & 22.93
& 90.42 & 39.10
& \textbf{94.69} & \textbf{21.15}
& \underline{94.83} & \textbf{21.16} \\

\rowcolor{gray!12}
NegSep (ours)
& \textbf{99.66} & \textbf{1.21}
& 94.99 & 21.75
& 90.60 & 38.93
& \underline{93.92} & \underline{23.97}
& 94.79 & \underline{21.47} \\
\bottomrule
\end{tabular}
}
\end{table*}

\subsection{Main Results}
\noindent\textbf{Results on ImageNet-1K OOD Datasets.}
Tab.~\ref{tab:main_benchmark} summarizes performance on the four standard ImageNet-1K OOD benchmarks. NegSep achieves an AUROC of 99.66\% and an FPR95 of 1.21\% on iNaturalist, while also improving over NegRefine on the scene-centric SUN and Places datasets. In particular, AUROC improves from 94.64\% to 94.99\% on SUN, while NegSep achieves comparable performance on Places with 90.60\% AUROC. Overall, NegSep remains competitive on the standard benchmark while requiring no prompt learning or additional training.

\begin{table}[t]
\centering
\caption{OOD detection results on WaterBirds--Placesbg with spurious background correlations and ImageNet subset evaluations.}
\label{tab:spurious}
\scriptsize
\setlength{\tabcolsep}{2.5pt}
\renewcommand{\arraystretch}{1.08}
\resizebox{\columnwidth}{!}{%
\begin{tabular}{l cc|cc|cc|cc|cc}
\toprule
ID
& \multicolumn{2}{c|}{WaterBirds}
& \multicolumn{2}{c|}{ImageNet-10}
& \multicolumn{2}{c|}{ImageNet-10}
& \multicolumn{2}{c|}{ImageNet-20}
& \multicolumn{2}{c}{ImageNet-99} \\

OOD
& \multicolumn{2}{c|}{Placesbg}
& \multicolumn{2}{c|}{ImageNet-20}
& \multicolumn{2}{c|}{ImageNet-99}
& \multicolumn{2}{c|}{ImageNet-10}
& \multicolumn{2}{c}{ImageNet-10} \\

\cmidrule(lr){2-3}\cmidrule(lr){4-5}\cmidrule(lr){6-7}\cmidrule(lr){8-9}\cmidrule(lr){10-11}
Methods
& AUROC $\uparrow$ & FPR95 $\downarrow$
& AUROC $\uparrow$ & FPR95 $\downarrow$
& AUROC $\uparrow$ & FPR95 $\downarrow$
& AUROC $\uparrow$ & FPR95 $\downarrow$
& AUROC $\uparrow$ & FPR95 $\downarrow$ \\
\midrule

NegLabel
& 87.57 & 30.13
& 98.80 & 5.00
& 99.45 & 1.89
& 98.04 & 11.60
& 89.53 & 52.89 \\

CSP
& \underline{90.57} & \underline{14.39}
& \underline{99.02} & \textbf{3.30}
& \textbf{99.50} & 1.78
& 98.79 & 3.40
& 91.21 & 44.35 \\

NegRefine
& 90.41 & 14.90
& 98.95 & \underline{3.89}
& 99.21 & 2.24
& \textbf{99.19} & \textbf{2.28}
& \textbf{91.68} & \textbf{40.99} \\

\rowcolor{gray!12}
NegSep (ours)
& \textbf{93.15} & \textbf{11.19}
& \textbf{99.14} & 4.10
& \underline{99.49} & \textbf{1.72}
& \underline{98.83} & 3.40
& 91.02 & 44.80 \\

\bottomrule
\end{tabular}%
}
\end{table}

\noindent\textbf{Results on Spurious OOD and ImageNet Subsets.}
Following NegRefine~\cite{Ansari_2025_ICCV}, we further evaluate NegSep on a shortcut-sensitive benchmark and representative ImageNet subset splits in Tab.~\ref{tab:spurious}, focusing on negative-label-based methods. On WaterBirds--Placesbg, NegSep achieves the best
performance, improving AUROC from 90.41\% to 93.15\% and reducing FPR95 from 14.90\% to 11.19\% compared with NegRefine.  We also evaluate object-centric shifts across representative ImageNet subset pairs. NegSep remains competitive across these object-centric shifts while substantially improving performance on the shortcut-sensitive WaterBirds--Placesbg setting.

\subsection{Failure Analysis under Background Shortcuts}
\newcommand{\best}[1]{\textbf{#1}}

\begin{table*}[t]
\centering
\scriptsize
\renewcommand{\arraystretch}{1.2}
\setlength{\heavyrulewidth}{0.9pt}

\caption{Branch-wise behavior under semantic negative-label separation.
$S_{bg}$ and $S_{nbg}$ denote scores computed using background-related and non-background negative labels, respectively.}
\label{tab:label_composition}

\resizebox{\textwidth}{!}{
\begin{tabular}{lcc|cc|cc|cc|cc}
\toprule

ID
& \multicolumn{2}{c|}{ImageNet-1K}
& \multicolumn{2}{c|}{ImageNet-1K}
& \multicolumn{2}{c|}{ImageNet-1K}
& \multicolumn{2}{c|}{ImageNet-1K}
& \multicolumn{2}{c}{WaterBirds} \\

OOD
& \multicolumn{2}{c|}{iNaturalist}
& \multicolumn{2}{c|}{SUN}
& \multicolumn{2}{c|}{Places}
& \multicolumn{2}{c|}{Textures}
& \multicolumn{2}{c}{Placesbg} \\

\cmidrule(lr){2-3}
\cmidrule(lr){4-5}
\cmidrule(lr){6-7}
\cmidrule(lr){8-9}
\cmidrule(lr){10-11}

Score
& AUROC $\uparrow$ & FPR95 $\downarrow$
& AUROC $\uparrow$ & FPR95 $\downarrow$
& AUROC $\uparrow$ & FPR95 $\downarrow$
& AUROC $\uparrow$ & FPR95 $\downarrow$
& AUROC $\uparrow$ & FPR95 $\downarrow$ \\

\midrule

$S_{bg}$
& 96.22 & 18.42
& 95.89 & 17.96
& 91.60 & 34.68
& 95.19 & 20.37
& 93.71 & 10.39 \\

$S_{nbg}$
& 99.75 & 0.83
& 93.59 & 27.98
& 88.95 & 46.44
& 90.35 & 41.74
& 90.40 & 22.62 \\

\rowcolor{gray!12}
$S_{NegSep}$
& 99.66 & 1.21
& 94.99 & 21.75
& 90.60 & 38.93
& 93.92 & 23.97
& 93.15 & 11.19 \\

\bottomrule
\end{tabular}
}

\end{table*}

\noindent\textbf{Negative Label Composition and Domain Bias.}
Our analysis reveals substantial compositional imbalance in the negative label lexicon and corresponding domain-dependent behavior in OOD detection. Plant-name terms, including \textit{gloriosa} and \textit{erysimum}, account for over 54\% of the lexicon, potentially favoring taxonomic or biological OOD concepts such as those in iNaturalist, while scene-level concepts remain relatively sparse. The limited scene-level coverage may also be partly related to NegRefine's vocabulary refinement, which reduces some location-related concepts~\cite{Ansari_2025_ICCV}. As shown in Tab.~\ref{tab:label_composition}, the background-aware branch ($S_{bg}$) performs better on scene-centric or background-sensitive datasets despite using only 1,076 labels, whereas the non-background branch ($S_{nbg}$) is stronger on the taxonomic iNaturalist benchmark. This suggests that negative-label effectiveness depends not only on vocabulary size but also on its semantic alignment with the target domain. Although $S_{\mathrm{bg}}$ alone slightly outperforms the combined score on WaterBirds--Placesbg
(93.71 vs. 93.15 AUROC), its performance is substantially lower on iNaturalist (96.22 vs. 99.66 AUROC). Since the OOD domain is generally unknown in zero-shot detection, selecting a branch based on the target domain would require prior knowledge of the OOD distribution. NegSep therefore aggregates the two branches to provide a domain-agnostic scoring function that balances their complementary strengths.


\begin{figure*}[t]
\centering

\begin{minipage}[t]{0.48\textwidth}
\vspace{0pt}
\centering

\captionof{table}{
OOD detection performance on setting-specific shortcut-prone subsets identified using predefined texture–class and background–class associations. In each setting, the first and second lines denote the ID and OOD datasets, respectively. 
}
\label{tab:shortcut_rate}

\resizebox{0.8\linewidth}{!}{%
\begin{tabular}{l|ccc}
\toprule
Setting
& \multicolumn{3}{c}{OOD Detection Rate (\%) $\uparrow$} \\
\cmidrule(lr){2-4}
& CSP & NegRefine & NegSep \\
\midrule

\begin{tabular}{@{}l@{}}
ImageNet-1K\\
Textures
\end{tabular}
& 51.39 & 53.79 & \textbf{55.81} \\

\cmidrule(lr){1-4}

\begin{tabular}{@{}l@{}}
WaterBirds\\
Placesbg
\end{tabular}
& 85.72 & 84.23 & \textbf{87.43} \\

\bottomrule
\end{tabular}%
}

\end{minipage}
\hfill
\begin{minipage}[t]{0.48\textwidth}
\vspace{0pt}
\centering

\begin{subfigure}[t]{0.48\linewidth}
    \centering
    \includegraphics[width=\linewidth]{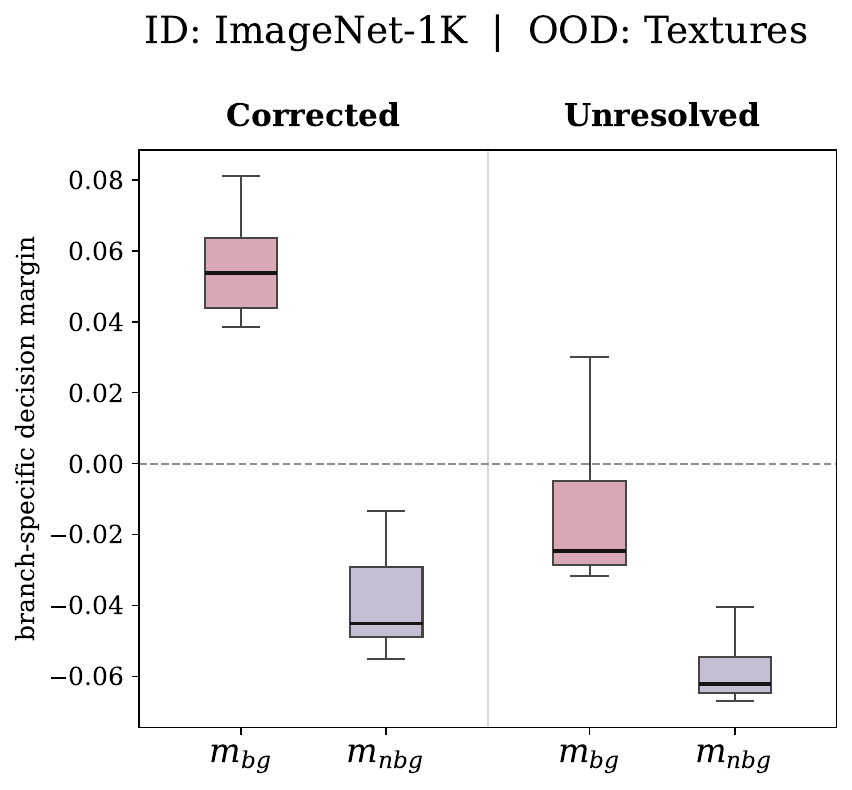}
\end{subfigure}
\hfill
\begin{subfigure}[t]{0.48\linewidth}
    \centering
    \includegraphics[width=\linewidth]{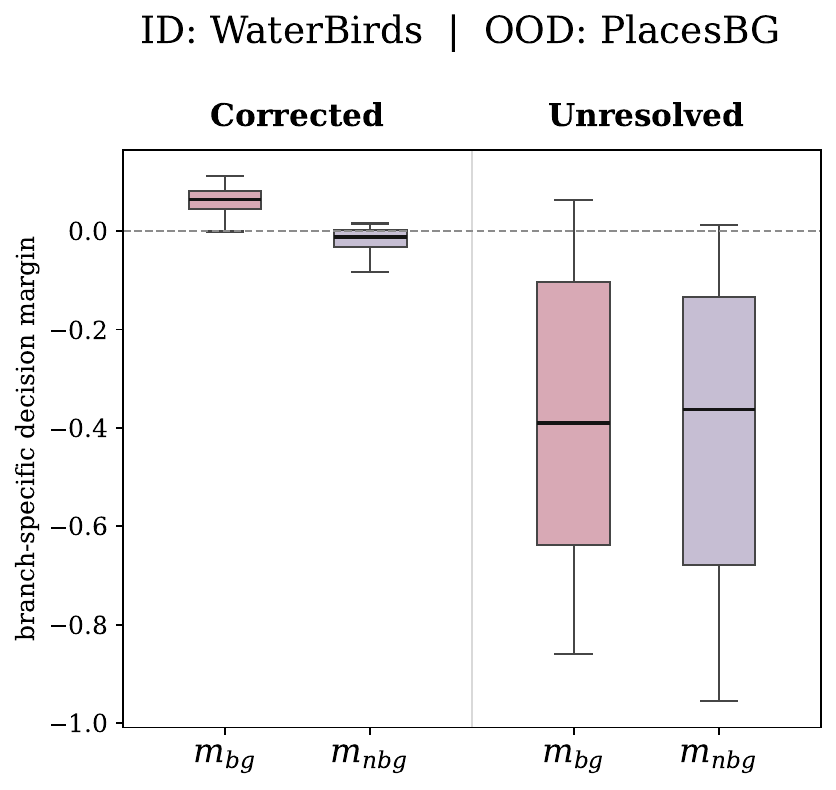}
\end{subfigure}

\captionof{figure}{
Branch-level mechanism analysis on shortcut-prone OOD samples. Positive margins indicate OOD-side predictions under branch-specific 95\% ID-TPR thresholds. In NegSep-corrected cases, the background branch typically moves to the OOD side while the non-background branch remains ID-biased.
}
\label{fig:branch_mechanism}

\end{minipage}

\end{figure*}


\noindent\textbf{Failure Analysis on Shortcut-Prone Samples.}
We further analyze shortcut-prone OOD samples in ImageNet-1K--Textures and WaterBirds--Placesbg. For Textures, we identify samples whose top-5 CLIP predictions include an ID label associated with the corresponding texture category among 68 manually annotated pairs. For WaterBirds--Placesbg, we identify samples whose top-1 CLIP prediction matches the benchmark-defined background--class association (water--waterbird or land--landbird).
These setting-specific criteria reflect the different ID label spaces and shortcut structures of the two benchmarks (Appendix~\ref{sec:shortcut_subset}).
The resulting subsets account for 14.04\% of Textures and 86.64\% of Placesbg samples. The full-set and shortcut-prone subset evaluations
use the same OOD image set and method-specific
95\% ID-TPR thresholds. Unlike aggregate benchmark results, this analysis focuses on samples exhibiting predefined shortcut-associated ID-label attraction. As shown in Tab.~\ref{tab:shortcut_rate}, NegSep achieves the highest OOD detection rate
in both settings, suggesting improved robustness on these shortcut-prone subsets.

\noindent\textbf{Branch-level Mechanism Analysis.}
To examine which branch provides the corrective signal under shortcut-induced false ID acceptance, we analyze shortcut-prone OOD samples misclassified by NegRefine. We divide these samples into \textit{Corrected}, where NegSep successfully rejects them as OOD, and \textit{Unresolved}, where both NegRefine and NegSep falsely accept them as ID. For each branch, we define a branch-specific margin $m_b=\gamma_b-S_b(x)$ using its own 95\% ID-TPR threshold, where positive values indicate an OOD-side prediction. As shown in Fig.~\ref{fig:branch_mechanism}, corrected samples tend to exhibit a positive background-branch margin while the non-background branch remains on the ID side. By contrast, unresolved samples tend to remain on the ID side under both branches, suggesting that background evidence alone is insufficient for these harder cases. Specifically, 69.7\% of corrected samples on WaterBirds--Placesbg and 91.3\% on ImageNet--Textures are classified as OOD by $S_{bg}$ alone while remaining on the ID side under $S_{nbg}$. This suggests that background-related negative evidence provides an important complementary OOD signal in NegSep-corrected shortcut cases. Importantly, this does not imply that $S_{bg}$ is uniformly stronger; rather, it provides a complementary corrective signal specifically for shortcut-sensitive failures.


\begin{table*}[t]
\centering
\scriptsize
\setlength{\tabcolsep}{1.6pt}
\renewcommand{\arraystretch}{1.35}
\setlength{\heavyrulewidth}{0.9pt}

\caption{Ablation of negative-label scoring and semantic separation.
The single-pool control uses the same refined negative-label vocabulary without $S_{MM}$ or semantic partitioning.
Random-partition results are reported as mean $\pm$ standard deviation
over five partitions with matched subset sizes.
The corresponding semantic-partition results are reported in
Tab.~\ref{tab:label_composition}.}
\label{tab:random_split}

\resizebox{\textwidth}{!}{
\begin{tabular}{lcc|cc|cc|cc|cc}
\toprule
ID
& \multicolumn{2}{c|}{ImageNet-1K}
& \multicolumn{2}{c|}{ImageNet-1K}
& \multicolumn{2}{c|}{ImageNet-1K}
& \multicolumn{2}{c|}{ImageNet-1K}
& \multicolumn{2}{c}{WaterBirds} \\

OOD
& \multicolumn{2}{c|}{iNaturalist}
& \multicolumn{2}{c|}{SUN}
& \multicolumn{2}{c|}{Places}
& \multicolumn{2}{c|}{Textures}
& \multicolumn{2}{c}{Placesbg} \\

\cmidrule(lr){2-3}
\cmidrule(lr){4-5}
\cmidrule(lr){6-7}
\cmidrule(lr){8-9}
\cmidrule(lr){10-11}

Score
& AUROC $\uparrow$ & FPR95 $\downarrow$
& AUROC $\uparrow$ & FPR95 $\downarrow$
& AUROC $\uparrow$ & FPR95 $\downarrow$
& AUROC $\uparrow$ & FPR95 $\downarrow$
& AUROC $\uparrow$ & FPR95 $\downarrow$ \\

\midrule

Single-Pool
& 99.69 & 1.05
& 94.67 & 23.66
& 90.33 & 41.09
& 92.65 & 32.55
& 90.91 & 20.23 \\

$S_{bg}$ (random)
& 99.67{\scriptsize $\pm$0.01} & 1.31{\scriptsize $\pm$0.05}
& 94.74{\scriptsize $\pm$0.31} & 23.26{\scriptsize $\pm$1.37}
& 90.27{\scriptsize $\pm$0.33} & 40.25{\scriptsize $\pm$1.28}
& 94.11{\scriptsize $\pm$0.28} & 23.59{\scriptsize $\pm$0.88}
& 91.99{\scriptsize $\pm$0.45} & 15.51{\scriptsize $\pm$1.48} \\

$S_{nbg}$ (random)
& 99.69{\scriptsize $\pm$0.00} & 1.19{\scriptsize $\pm$0.02}
& 94.93{\scriptsize $\pm$0.06} & 21.84{\scriptsize $\pm$0.24}
& 90.58{\scriptsize $\pm$0.06} & 39.01{\scriptsize $\pm$0.32}
& 93.85{\scriptsize $\pm$0.07} & 24.28{\scriptsize $\pm$0.12}
& 91.79{\scriptsize $\pm$0.11} & 16.40{\scriptsize $\pm$0.43} \\

$S_{NegSep}$ (random)
& 99.69{\scriptsize $\pm$0.00} & 1.18{\scriptsize $\pm$0.00}
& 94.95{\scriptsize $\pm$0.01} & 21.71{\scriptsize $\pm$0.08}
& 90.60{\scriptsize $\pm$0.01} & 38.99{\scriptsize $\pm$0.12}
& 93.94{\scriptsize $\pm$0.01} & 23.85{\scriptsize $\pm$0.08}
& 91.97{\scriptsize $\pm$0.38} & 15.50{\scriptsize $\pm$1.40} \\

\bottomrule
\end{tabular}
}
\end{table*}
\begin{table}[t]
\centering
\small
\setlength{\tabcolsep}{5pt}

\caption{Inference latency breakdown and total comparison.}
\label{tab:computational_efficiency}

\resizebox{0.35\linewidth}{!}{%
\begin{tabular}{l r}
\toprule
\textbf{Component} & \textbf{Latency (ms/image)} \\
\midrule
CLIP image encode & 7.17 \\
dot products & 0.19 \\
$S_{NegLabel}$ & 4.94 \\
$S_{MM}$ & 27.03 \\
$S_{NegSep}$ & 9.42 \\
\midrule
NegRefine & 39.32 \\
NegSep (ours) & \textbf{16.78} \\
\bottomrule
\end{tabular}%
}
\end{table}

\subsection{Ablation Studies}
\label{sec:ablation}

\noindent\textbf{Effect of Scoring Separation.}
To examine whether NegSep's improvements arise solely from removing
NegRefine's multi-matching score ($S_{MM}$), we introduce a single-pool control that uses the same 6,370 refined negative labels without
$S_{MM}$ or semantic partitioning. This control follows NegSep's
scoring configuration, using $G=10$ groups and $\tau=0.01$, but
evaluates all negative labels within a unified pool.
As shown in Tab.~\ref{tab:random_split}, NegSep outperforms the
single-pool control on background-sensitive benchmarks, with
improvements of 2.24 percentage points in AUROC and 9.04 points
in FPR95 on WaterBirds--PlacesBG. These results indicate that
NegSep's gains cannot be explained solely by removing $S_{MM}$,
although the comparison also reflects differences in grouping
and branch aggregation.

\noindent\textbf{Effect of Semantic Negative Separation.}
To assess whether the proposed semantic partition is meaningful, we compare it with five random partitions with matched subset sizes (1,076 and 5,294 labels) in Tab.~\ref{tab:random_split}. Each partition is sampled without replacement and evaluated using the same $G=10$ grouping and scoring procedure as NegSep. For each split, we compute $S_{bg}$, $S_{nbg}$, and their aggregated score $S_{NegSep}$. 

Random partitions achieve competitive aggregate performance but exhibit limited branch specialization across datasets. In contrast, semantic partitioning produces distinct domain-dependent behavior: $S_{bg}$ performs better on scene-centric and background-sensitive datasets, whereas $S_{nbg}$ is stronger on object-centric settings such as iNaturalist. On WaterBirds--Placesbg, semantic partitioning
further improves AUROC from 91.97 to 93.15 and reduces FPR95 from 15.50 to 11.19 compared with random partitioning. These findings indicate that semantic separation primarily provides interpretable, domain-dependent branch specialization, alongside an additional improvement in shortcut-sensitive detection.


\noindent\textbf{Computational Efficiency.}
We compare the computational cost of NegSep with NegRefine in Tab.~\ref{tab:computational_efficiency}. Both methods use the same CLIP ViT-B/16 image encoder, while NegRefine additionally computes $S_{MM}$ using compound positive--negative prompts. Under the same CUDA setting, averaged over 50 images after 10 warm-up iterations, NegSep requires 16.78 ms/image compared with 39.32 ms/image for NegRefine, yielding approximately $2.3\times$ faster inference. This efficiency mainly comes from avoiding the additional multi-matching computation required by NegRefine.

\section{Conclusions}
\label{sec:conclusion}
In this paper, we analyze background-shortcut failures in negative-label-based zero-shot OOD detection and show that negative-label composition plays an important role in shortcut robustness. Based on this analysis, we propose NegSep, a training-free framework that separates background-related and non-background negative evidence and evaluates them through independently normalized scoring branches. Shortcut-prone subset and branch-level analyses show that background-related negative evidence provides complementary OOD signals for samples spuriously attracted toward ID labels by contextual cues. NegSep substantially improves detection under spurious-background shifts while remaining competitive on standard and object-centric OOD benchmarks. Together, these results highlight the importance of explicitly modeling background-related negative evidence for improving shortcut robustness in training-free negative-label OOD detection.

\begin{ack}
This work was supported by the Institute of Information \& Communications Technology Planning \& Evaluation (IITP) grant funded by the Korea government (MSIT) [RS-2021-II211341, Artificial Intelligence Graduate School Program (Chung-Ang University)] and by the National Research Foundation of Korea (NRF) grant funded by the Korea government (MSIT) (RS-2025-00556246).
\end{ack}

\bibliographystyle{plainnat}
\bibliography{main}


\appendix

\section{Additional Analyses and Ablation Studies}

\subsection{Effect of Power-Mean Aggregation}
To study the effect of final score aggregation, we evaluate several strategies for combining the background-aware score $S_{bg}$ and the non-background score $S_{nbg}$, including the minimum operator, geometric mean, arithmetic mean, softmax-gated mean, and the proposed power mean. The results are summarized in Tab.~\ref{tab:aggregation}.
Each aggregation strategy reflects a different way of combining the two decoupled branches. The minimum operator provides a conservative decision rule by selecting the lower score, while the geometric and arithmetic means symmetrically average the two scores. The softmax-gated mean assigns adaptive weights to $S_{bg}$ and $S_{nbg}$
by applying a softmax to the maximum negative-label similarity within each branch. Overall, these strategies produce comparable performance, suggesting that both branches provide useful and complementary evidence for OOD detection.
However, the minimum operator performs less consistently on scene-centric datasets such as SUN and Places, where overly suppressing one branch can degrade the final score. Simple averaging methods are more stable, but they treat both branches equally regardless of their relative confidence. In contrast, the proposed power mean with $p=2$ emphasizes stronger evidence while still preserving contributions from both branches. As shown in Tab.~\ref{tab:aggregation}, the power mean yields marginally the best average performance, while the comparable results across simple averaging strategies indicate low sensitivity to the aggregation choice.

\subsection{Effect of LLM Choice for Label Decomposition.}
\label{sec:llm_comparison}
We evaluate the sensitivity of NegSep to different instruction-tuned LLMs used for label decomposition. As shown in Tab.~\ref{tab:llm_comparison}, all LLM choices yield highly similar performance across the ImageNet-1K OOD benchmark, indicating low sensitivity to the specific LLM backbone. This stability is facilitated by the fact that the LLM is used only once offline and by our prompt explicitly defining the background-related categories. The final background/non-background label partitions are publicly available in our code repository.

\subsection{Evaluation with the CSP Negative Label Set}
To further analyze the impact of negative label composition, we evaluate NegSep using the original negative label set employed in CSP prior to the filtering process introduced in NegRefine. The results are summarized in Tab.~\ref{tab:analysis_4}.
We observe trends similar to those reported in the main experiments. The background-aware branch ($S_{bg}$) shows stronger performance on scene-centric datasets such as SUN and Places, whereas the non-background branch ($S_{nbg}$) performs best on the object-centric dataset iNaturalist. When the two branches are combined, the final score maintains relatively balanced performance across the benchmarks. Interestingly, even without additional label filtering, the same scene–object trade-off pattern is observed between the two branches. This suggests that separating background-related and non-background negative labels leads to different dataset sensitivities that consistently appear across different negative label pools. In particular, the results indicate that the structural separation of the negative label space produces similar behavior even when the underlying lexicon changes, revealing a consistent pattern in how scene-related and object-centric evidence contribute to OOD detection.

\begin{table*}[t]
\caption{Effect of different final score aggregation strategies for combining the background-aware score $S_{bg}$ and the non-background score $S_{nbg}$.}
\label{tab:aggregation}
\centering

\scriptsize
\setlength{\tabcolsep}{2pt}
\renewcommand{\arraystretch}{1.0}
\setlength{\heavyrulewidth}{1.0pt}

\resizebox{0.97\textwidth}{!}{%
\begin{tabular}{l cc cc cc cc cc}
\toprule
\multirow{2}{*}{Scoring Function}
& \multicolumn{2}{c}{iNaturalist}
& \multicolumn{2}{c}{SUN}
& \multicolumn{2}{c}{Places}
& \multicolumn{2}{c}{Textures}
& \multicolumn{2}{c}{Average} \\

\cmidrule(lr){2-3}\cmidrule(lr){4-5}\cmidrule(lr){6-7}\cmidrule(lr){8-9}\cmidrule(lr){10-11}

& AUROC$\uparrow$ & FPR95$\downarrow$
& AUROC$\uparrow$ & FPR95$\downarrow$
& AUROC$\uparrow$ & FPR95$\downarrow$
& AUROC$\uparrow$ & FPR95$\downarrow$
& AUROC$\uparrow$ & FPR95$\downarrow$ \\
\midrule

$\min(S_{bg}, S_{nbg})$
& \textbf{99.73} & 1.02
& 94.12 & 26.45
& 89.66 & 43.50
& 93.40 & 25.85
& 94.23 & 24.21 \\

geometric mean
& 99.69 & 1.19
& 94.92 & 21.90
& 90.54 & 39.36
& 93.88 & 24.13
& 94.76 & 21.65 \\

arithmetic mean
& 99.68 & 1.21
& 94.95 & 21.83
& 90.57 & 39.17
& 93.90 & 24.01
& 94.78 & 21.56 \\

softmax-gated mean
& \textbf{99.73} & \textbf{0.98}
& 94.18 & 26.28
& 89.71 & 43.25
& 93.15 & 28.05
& 94.19 & 24.64 \\

\rowcolor{gray!12}
power mean
& 99.66 & 1.21
& \textbf{94.99} & \textbf{21.75}
& \textbf{90.60} & \textbf{38.93}
& \textbf{93.92} & \textbf{23.97}
& \textbf{94.79} & \textbf{21.47} \\

\bottomrule
\end{tabular}%
}
\end{table*}
\begin{table*}[t]
\centering
\caption{Comparison of LLM choices for label decomposition.}
\label{tab:llm_comparison}
\vspace{0.5mm}
\resizebox{\linewidth}{!}{%
\begin{tabular}{lcc|cc|cc|cc|cc}
\toprule
\multirow{2}{*}{Methods} 
& \multicolumn{2}{c|}{iNaturalist}
& \multicolumn{2}{c|}{SUN}
& \multicolumn{2}{c|}{Places}
& \multicolumn{2}{c|}{Textures}
& \multicolumn{2}{c}{Average} \\
\cmidrule(lr){2-3} 
\cmidrule(lr){4-5} 
\cmidrule(lr){6-7} 
\cmidrule(lr){8-9} 
\cmidrule(lr){10-11}
& AUROC $\uparrow$ & FPR95 $\downarrow$
& AUROC $\uparrow$ & FPR95 $\downarrow$
& AUROC $\uparrow$ & FPR95 $\downarrow$
& AUROC $\uparrow$ & FPR95 $\downarrow$
& AUROC $\uparrow$ & FPR95 $\downarrow$ \\
\midrule
\rowcolor{gray!15}
Qwen2.5-14B
& 99.66 & 1.21 
& 94.99 & 21.75 
& 90.60 & 38.93 
& 93.92 & 23.97 
& 94.79 & 21.47 \\
Qwen2.5-7B
& 99.66 & 1.19 
& 94.98 & 21.70 
& 90.57 & 38.96 
& 94.02 & 23.58 
& 94.81 & 21.36 \\
Mistral-7B
& 99.68 & 1.20 
& 95.00 & 21.59 
& 90.60 & 38.78 
& 94.00 & 23.69 
& 94.82 & 21.32 \\
Llama-3.1-8B
& 99.69 & 1.18 
& 94.91 & 21.59 
& 90.56 & 39.23 
& 93.92 & 23.87 
& 94.77 & 21.47 \\
\bottomrule
\end{tabular}%
}
\end{table*}
\begin{table*}[t]
\caption{Evaluation of NegSep using the original negative label set from CSP. We report the results of $S_{bg}$, $S_{nbg}$, and the final NegSep score.}
\label{tab:analysis_4}
\centering
\scriptsize
\setlength{\tabcolsep}{2pt}
\renewcommand{\arraystretch}{1.1}

\resizebox{0.97\linewidth}{!}{%
\begin{tabular}{l cc cc cc cc cc}
\toprule
Methods
& \multicolumn{2}{c}{iNaturalist}
& \multicolumn{2}{c}{SUN}
& \multicolumn{2}{c}{Places}
& \multicolumn{2}{c}{Textures}
& \multicolumn{2}{c}{Average} \\
\cmidrule(lr){2-3}\cmidrule(lr){4-5}\cmidrule(lr){6-7}\cmidrule(lr){8-9}\cmidrule(lr){10-11}

& AUROC$\uparrow$ & FPR95$\downarrow$
& AUROC$\uparrow$ & FPR95$\downarrow$
& AUROC$\uparrow$ & FPR95$\downarrow$
& AUROC$\uparrow$ & FPR95$\downarrow$
& AUROC$\uparrow$ & FPR95$\downarrow$ \\
\midrule

$S_{bg}$ (CSP set)
& 95.23 & 24.08
& \textbf{96.72} & \textbf{13.34}
& \textbf{93.30} & \textbf{27.48}
& \textbf{93.87} & \textbf{27.23}
& 94.78 & 23.03 \\

$S_{nbg}$ (CSP set)
& \textbf{99.74} & \textbf{0.94}
& 93.86 & 27.95
& 89.28 & 46.40
& 89.59 & 45.82
& 93.12 & 30.28 \\

\rowcolor{gray!12}
$S_{NegSep}$ (CSP set)
& 99.63 & 1.42
& 96.10 & 15.84
& 92.31 & 31.98
& 92.98 & 28.48
& \textbf{95.26} & \textbf{19.43} \\

\bottomrule
\end{tabular}%
}
\end{table*}

\begin{table*}[t]
\centering
\scriptsize
\setlength{\tabcolsep}{2pt}
\renewcommand{\arraystretch}{1.3}
\setlength{\heavyrulewidth}{0.9pt}

\caption{Additional controls for scoring separation.
Results are reported as AUROC (\%) $\uparrow$ and FPR95
(\%) $\downarrow$ using the same refined negative-label
vocabulary.}
\label{tab:additional_scoring_controls}

\resizebox{\textwidth}{!}{
\begin{tabular}{lcc|cc|cc|cc|cc}
\toprule
ID
& \multicolumn{2}{c|}{ImageNet-1K}
& \multicolumn{2}{c|}{ImageNet-1K}
& \multicolumn{2}{c|}{ImageNet-1K}
& \multicolumn{2}{c|}{ImageNet-1K}
& \multicolumn{2}{c}{WaterBirds} \\

OOD
& \multicolumn{2}{c|}{iNaturalist}
& \multicolumn{2}{c|}{SUN}
& \multicolumn{2}{c|}{Places}
& \multicolumn{2}{c|}{Textures}
& \multicolumn{2}{c}{PlacesBG} \\

\cmidrule(lr){2-3}
\cmidrule(lr){4-5}
\cmidrule(lr){6-7}
\cmidrule(lr){8-9}
\cmidrule(lr){10-11}

Method
& AUROC $\uparrow$ & FPR95 $\downarrow$
& AUROC $\uparrow$ & FPR95 $\downarrow$
& AUROC $\uparrow$ & FPR95 $\downarrow$
& AUROC $\uparrow$ & FPR95 $\downarrow$
& AUROC $\uparrow$ & FPR95 $\downarrow$ \\

\midrule

NegRefine w/o $S_{MM}$
& 99.66 & 1.27
& 95.04 & 20.94
& 90.90 & 37.49
& 95.06 & 19.68
& 90.80 & 14.81 \\

Single-Pool (contiguous)
& 99.69 & 1.05
& 94.67 & 23.66
& 90.33 & 41.09
& 92.65 & 32.55
& 90.91 & 20.23 \\

Single-Pool (shuffled)
& 99.68 & 1.18
& 94.96 & 21.84
& 90.71 & 38.52
& 93.91 & 24.17
& 91.72 & 16.79 \\

Joint Normalization
& 99.68 & 1.17
& 94.99 & 21.67
& 90.72 & 38.52
& 93.97 & 23.72
& 91.90 & 16.08 \\

\rowcolor{gray!12}
\rowcolor{gray!12}
NegSep
& 99.66 & 1.21
& 94.99 & 21.75
& 90.60 & 38.93
& 93.92 & 23.97
& 93.15 & 11.19 \\

\bottomrule
\end{tabular}
}
\end{table*}

\begin{figure}[t]
  \centering
  \makebox[\columnwidth][c]{%
    \includegraphics[width=1.0\columnwidth]{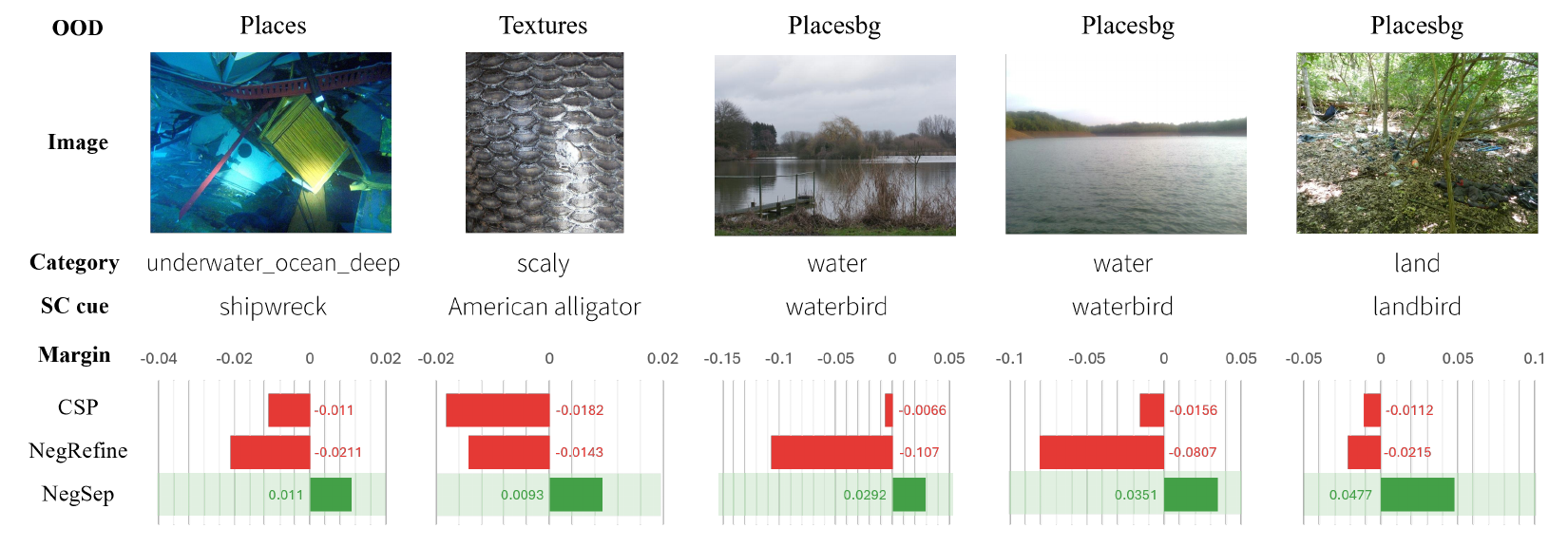}
  }
  \caption{Effect of background-aware negative label separation. CSP and NegRefine tend to produce ID-biased margins under strong texture or background cues, while NegSep yields positive margins under the method-specific threshold, indicating improved ID/OOD separation.
  }
  \label{fig:qualitative_results}
\end{figure}

\subsection{Qualitative Evidence of Shortcut Mitigation.}
Fig.~\ref{fig:qualitative_results} shows representative OOD samples with strong scene-, texture-, and background-related shortcut cues. For each method, we report the decision margin $m(x)=\gamma_m-S_m(x)$, where $S_m(x)$ is the method-specific ID confidence score and $\gamma_m$ is the corresponding 95\% ID-TPR threshold. Thus, positive margins indicate correct OOD detection, while negative margins indicate false acceptance as ID. CSP and NegRefine yield negative margins on these examples, suggesting that shortcut cues such as shipwreck context, scaly texture, and water background keep the samples on the ID side of the decision boundary. In contrast, NegSep yields positive margins across all examples, indicating improved ID/OOD separation under each method-specific threshold. These qualitative examples are consistent with the subset-level findings in Tab.~\ref{tab:shortcut_rate}, showing that NegSep improves sample-level decisions under strong shortcut cues.

\subsection{Additional Controls for Scoring Separation}
\label{sec:scoring_controls}

We evaluate additional controls using the same refined vocabulary
of 6,370 negative labels. The single-pool control follows NegSep's
scoring configuration but evaluates all labels jointly without
$S_{MM}$ or semantic separation. We also consider NegRefine without
$S_{MM}$, preserving its original scoring configuration, and a
shuffled single-pool variant to examine sensitivity to label ordering.
As shown in Tab.~\ref{tab:additional_scoring_controls}, NegSep
outperforms both single-pool variants on WaterBirds--PlacesBG.
In particular, NegSep achieves 93.15 AUROC and 11.19 FPR95, compared with 91.72 and 16.79 for the shuffled single-pool control.
These results suggest that the improvement cannot be explained
solely by $S_{MM}$ removal or label ordering.

We further evaluate performance differences on WaterBirds--PlacesBG
using 5,000 paired bootstrap replicates, resampling ID and OOD
images separately. NegSep improves over the single-pool control by
2.24 AUROC points (95\% CI: [2.11, 2.37]) and over random partitioning by 1.18 points (95\% CI: [1.10, 1.26]).
All intervals exclude zero, with the random-partition comparison
reflecting test-sample uncertainty over five fixed partitions.

\section{Negative Label Decomposition Details}

\subsection{Background-related Labels}
This section describes how negative labels associated with background or scene context are identified and collected. These labels correspond to environmental cues (e.g., places, landscapes, or geographic entities) that may correlate with background signals in images rather than object-level semantics.

\noindent\textbf{Headword-based Classification.}
For adjective-based labels, we identify headwords indicating spatial or environmental context (e.g., \texttt{space}, \texttt{vista}, \texttt{area}, \texttt{landscape}, \texttt{scene}, \texttt{place}) and reassign labels ending with these headwords to the background label set.
Examples include phrases such as 
\texttt{ablaze pattern}, \texttt{aimless pattern}; 
\texttt{abandoned space}, \texttt{rocky space}; 
\texttt{dappled vista}, \texttt{snow-white vista}; 
\texttt{bar-shaped view}, \texttt{columniform view}; 
\texttt{axial area}, \texttt{deep-pink area}; 
\texttt{dark-blue landscape}, \texttt{rose-red landscape}; 
\texttt{frosted scene}, \texttt{ringed scene}; 
\texttt{earthbound environment}, \texttt{thorny environment}; 
and \texttt{ample place}, \texttt{timbered place}.

\noindent\textbf{Multi-Pass Semantic Classification via LLM.}
To isolate scene-centric nouns that induce background shortcuts in CLIP, we leverage the external knowledge of LLMs through a structured three-pass classification process. 
We categorize nouns as background labels ($Y_{\text{neg}}^{bg}$) if they are identified as:

\begin{itemize}
\item[(A)] Toponyms or named geographic places: 
\texttt{gibson desert}, \texttt{mariana islands}, \texttt{voyageurs national park}, \texttt{coeur dalene}.

\item[(B)] Man-made infrastructure: 
\texttt{autostrada}, \texttt{pump room}, \texttt{mastaba}, \texttt{heronry}, \texttt{pinetum}.

\item[(C)] Landforms or geological formations: 
\texttt{abyssal zone}, \texttt{pahoehoe}, \texttt{scablands}, \texttt{salt flat}.
\end{itemize}

Overall, the headword-based rule identifies 977 background-related labels, and the subsequent multi-pass LLM classification adds 99 additional nouns. 
This results in a total of 1,076 labels assigned to the background set $Y_{\text{neg}}^{bg}$.

\subsection{Non-background Labels}
The non-background label set ($Y_{\text{neg}}^{nbg}$) includes the remaining adjective and noun labels that are not assigned to the background category by the headword-based filtering or the multi-pass LLM classification described above. 
This set contains a total of 5,294 labels.

\section{Experimental Details}
\subsection{Main benchmark}
We follow the standard ImageNet-1K OOD detection benchmark used in prior work. ImageNet-1K is treated as the in-distribution (ID) dataset, while iNaturalist, SUN, Places365, and Textures (DTD) are used as out-of-distribution (OOD) datasets. Following the benchmark construction introduced in MOS~\cite{huang2021mos}, categories overlapping with ImageNet-1K are removed to ensure a clear semantic separation between ID and OOD classes.

\noindent\textbf{ImageNet-1K~\cite{deng2009imagenet}.}
ImageNet-1K contains 1,000 object categories with 1.28M training images, 50K validation images, and 100K test images. Following the commonly used evaluation protocol for OOD detection, the validation split is used as the ID dataset.

\noindent\textbf{iNaturalist~\cite{van2018inaturalist}.}
iNaturalist dataset contains approximately 859K images covering more than 5,000 species of plants and animals. To construct the OOD set, 110 plant categories that are absent from ImageNet-1K are manually selected, and 10,000 images are randomly sampled from these classes.

\noindent\textbf{SUN~\cite{xiao2010sun}.}
SUN is a scene recognition dataset consisting of 130,519 images from 397 scene categories. Since some categories overlap with ImageNet-1K, 50 nature-related scene classes that are unique to SUN are selected. 10,000 images are randomly sampled from these categories for evaluation.

\noindent\textbf{Places~\cite{zhou2017places}.}
Places is another large-scale scene dataset containing over 2.5 million images across more than 200 scene categories. From this dataset, 50 categories that do not overlap with ImageNet-1K are selected, and 10,000 images are randomly sampled to form the OOD dataset.

\noindent\textbf{Textures~\cite{cimpoi2014describing}.}
Textures contains 5,640 images from 47 texture categories, with 120 images per category. In our evaluation, the entire dataset is used as OOD data.
 
\subsection{Datasets for Hard OOD Detection}
In addition to the main benchmark, we evaluate our method on several hard OOD detection tasks, including WaterBirds vs. Placesbg for spurious OOD detection and ImageNet subset benchmarks (ImageNet-10, ImageNet-20, and ImageNet-99).

\noindent\textbf{WaterBirds~\cite{sagawa2019distributionally}.}
WaterBirds is designed to study spurious correlations between bird categories and background environments by compositing CUB-200 bird images~\cite{wah2011caltech} with water- and land-related backgrounds. In our setting, \textit{waterbird} and \textit{landbird} define the ID label space, while 10,000 water- or land-background images from Placesbg are used as OOD samples.

\noindent\textbf{ImageNet-10, ImageNet-20, and ImageNet-99.}
ImageNet-10 and ImageNet-20 were originally introduced in MCM~\cite{ming2022delving}.
Following NegRefine~\cite{Ansari_2025_ICCV}, we use ImageNet-99, which is obtained by removing the ``race car'' class from ImageNet-100 to avoid overlap with ImageNet-10. These subsets share similar semantic content and are used in a cross ID/OOD setting, making the detection task more challenging due to the smaller semantic gap between classes.


\begin{longtable}{@{}l c p{0.62\linewidth}@{}}
\caption{Texture--ImageNet shortcut associations used to construct
the shortcut-prone subset. The table contains 68 annotated pairs
across 17 DTD categories.}
\label{tab:texture_shortcut_pairs}\\

\toprule
DTD Category & \# Pairs & ImageNet ID Labels \\
\midrule
\endfirsthead

\multicolumn{3}{@{}l}{\small\itshape
Table~\ref{tab:texture_shortcut_pairs} (continued)}\\
\toprule
DTD Category & \# Pairs & ImageNet ID Labels \\
\midrule
\endhead

\midrule
\multicolumn{3}{r@{}}{\small\itshape Continued on next page}\\
\endfoot

\bottomrule
\endlastfoot

banded & 3 & sea snake, smooth green snake, zebra \\

braided & 2 & hamper, shopping basket \\

bubbly & 2 & brain coral, coral reef \\

cobwebbed & 4 & barn spider, European garden spider,
wolf spider, yellow garden spider \\

crosshatched & 1 & barn spider \\

dotted & 3 & Dalmatian, ladybug, leopard \\

grid & 1 & chain-link fence \\

honeycombed & 2 & brain coral, honeycomb \\

lined & 4 & brain coral, smooth green snake, tiger, zebra \\

meshed & 4 & chain mail, chain-link fence,
Geoffroy's spider monkey, wolf spider \\

perforated & 1 & honeycomb \\

polka-dotted & 2 & Dalmatian, ladybug \\

porous & 2 & brain coral, coral fungus \\

scaly & 20 & African rock python, alligator lizard,
American alligator, banded gecko, boa constrictor,
eastern diamondback rattlesnake, eastern hog-nosed snake,
European green lizard, frilled-necked lizard, garter snake,
green iguana, kingsnake, Komodo dragon, night snake,
Nile crocodile, ring-necked snake, sea snake,
sidewinder rattlesnake, smooth green snake, water snake \\

stratified & 4 & cliff, cliff dwelling, megalith, stone wall \\

striped & 11 & brain coral, coral reef, kingsnake,
smooth green snake, tabby cat, tiger, tiger beetle,
tiger cat, tiger shark, vine snake, zebra \\

woven & 2 & hamper, shopping basket \\

\midrule
\textbf{Total} & \textbf{68} & \\

\end{longtable}

\subsection{Shortcut-Prone Subset Construction}
\label{sec:shortcut_subset}

We construct shortcut-prone OOD subsets for two settings with clearly identifiable shortcut sources: ImageNet-1K as ID with Textures (DTD) as OOD, and WaterBirds as ID with Placesbg as OOD. The subsets are defined using setting-specific shortcut associations together with CLIP similarity to the ID labels.

\paragraph{Shortcut associations.}
For ImageNet--Textures, we manually annotate texture-induced shortcut associations between DTD categories and visually related ImageNet classes. For example, \textit{honeycombed} and \textit{perforated} are associated with \textit{honeycomb}, \textit{striped} with \textit{zebra} or \textit{tiger}, \textit{meshed} with \textit{chain-link fence} or \textit{chain mail}, and \textit{scaly} with \textit{kingsnake}. In total, we annotate 68 shortcut-associated $(\text{OOD category}, \text{ID label})$ pairs. The complete list of these associations is provided in Tab.~\ref{tab:texture_shortcut_pairs}.

For WaterBirds--Placesbg, we use the two background--class associations defined by the task: \textit{water} $\rightarrow$ \textit{waterbird} and \textit{land} $\rightarrow$ \textit{landbird}. Directionally mismatched pairs, such as \textit{water} with \textit{landbird}, are not treated as shortcuts.

\paragraph{Subset selection.}
For each OOD image, we compute the CLIP image embedding and ID-label text embeddings using the same prompt templates as in the main evaluation. Text embeddings are averaged across templates and L2-normalized. We then compute the raw cosine similarities
\[
\mathrm{sim}(x,y_i) = f_{\mathrm{img}}(x)^\top f_{\mathrm{text}}(y_i),
\]
without temperature scaling or softmax normalization.

For ImageNet--Textures, we inspect the top-5 most similar ID labels. An OOD image is marked as shortcut-prone if at least one of these labels forms an annotated shortcut association with its DTD category. For WaterBirds--Placesbg, where the ID label space contains only \textit{waterbird} and \textit{landbird}, we inspect only the top-1 prediction and mark the image as shortcut-prone when the predicted ID label matches the corresponding background association.

\paragraph{Subset statistics.}
This procedure identifies 792 of 5,640 Textures images (14.04\%) and 8,664 of 10,000 Placesbg images (86.64\%) as shortcut-prone. The substantially higher rate in WaterBirds--Placesbg reflects the construction of Placesbg from only water and land backgrounds, making directionally matched background--class associations frequent.

\subsection{Baselines Implementation Details}
\label{sec:baselines}
For all baseline methods, we follow the original implementations provided in their official GitHub repositories. In particular, ZOC is implemented following the same setup used in NegRefine, where the caption generator is upgraded to BLIP~\cite{li2022blip} while keeping the remaining implementation details unchanged from the original paper. For NegRefine, the results on SUN, Places, and Textures are obtained from the official GitHub repository, as these numbers are not reported in the original paper.

\subsection{Inference Timing Setup}
Inference latency is measured with batch size 1 in FP32 precision on a single NVIDIA GeForce RTX 3090 GPU. Each timing result is averaged over 50 images after 10 warm-up iterations. All compared methods use the same CUDA environment and CLIP ViT-B/16 backbone.

\subsection{Code Availability}
The core implementation of NegSep, negative-label
partitions, and evaluation scripts for the main
benchmarks are publicly available at
\url{https://github.com/kahyeon17/NegSep}.

\section{Limitations}
\label{sec:limitations}

NegSep relies on a semantic decomposition of the negative label space, and its effectiveness may depend on the coverage and composition of the underlying negative lexicon.
Our shortcut-specific analysis is limited to settings with clearly identifiable texture or background cues.
We leave evaluation across broader shortcut types and VLM backbones to future work.


\newpage

\end{document}